\documentclass[10pt,twocolumn,letterpaper]{article}

\usepackage[pagenumbers]{cvpr}
\usepackage[T1]{fontenc}
\usepackage{array,tabularx,multirow,makecell,longtable,placeins}
\usepackage{tikz}
\usetikzlibrary{arrows.meta,positioning}
\newcolumntype{Y}{>{\raggedright\arraybackslash}X}
\newcommand{\ours}{OCC-WAM}

\AtBeginDocument{
    \crefname{figure}{Figure}{Figures}
    \Crefname{figure}{Figure}{Figures}
    \crefname{table}{Table}{Tables}
    \Crefname{table}{Table}{Tables}
    \crefname{section}{Section}{Sections}
    \Crefname{section}{Section}{Sections}
    \crefname{equation}{Equation}{Equations}
    \Crefname{equation}{Equation}{Equations}
}

\usepackage{pifont}
\newcommand{\corrauthor}{\ding{41}}

\definecolor{cvprblue}{rgb}{0.21,0.49,0.74}
\usepackage[pagebackref,breaklinks,colorlinks,hypertexnames=false,allcolors=cvprblue]{hyperref}

\usepackage[capitalize]{cleveref}

\def\confName{CVPR}
\def\confYear{2027}

\title{Beyond Task Success: Benchmarking and Improving Manipulation Safety in Cluttered Scenes}

\author{%
  Zhiyu Li\textsuperscript{1}\quad
  Pengfei Chen\textsuperscript{2,\textdagger}\quad
  Kaiwen Duan\textsuperscript{2}\quad
  Lingxi Xie\textsuperscript{2,\textdaggerdbl}\\
  Jiannan Ge\textsuperscript{2}\quad
  Xinyue Huo\textsuperscript{2}\quad
  Dianmo Sheng\textsuperscript{1}\quad
  Qi Chu\textsuperscript{1}\\
  Tao Gong\textsuperscript{1,\corrauthor}\quad
  Nenghai Yu\textsuperscript{1}\quad
  Qi Tian\textsuperscript{2,\corrauthor}\\[5pt]
  {\normalsize\textsuperscript{1}University of Science and Technology of China, China}\\
  {\normalsize\textsuperscript{2}Huawei Technologies Ltd., China}%
}
\hypersetup{%
  pdftitle={Beyond Task Success: Benchmarking and Improving Manipulation Safety in Cluttered Scenes},
  pdfauthor={Zhiyu Li, Pengfei Chen, Kaiwen Duan, Lingxi Xie, Jiannan Ge, Xinyue Huo, Dianmo Sheng, Qi Chu, Tao Gong, Nenghai Yu, Qi Tian}%
}

\begin{document}
\makeatletter
\g@addto@macro\@maketitle{\noindent\begin{minipage}{\textwidth}
    \centering
    \includegraphics[width=\textwidth]{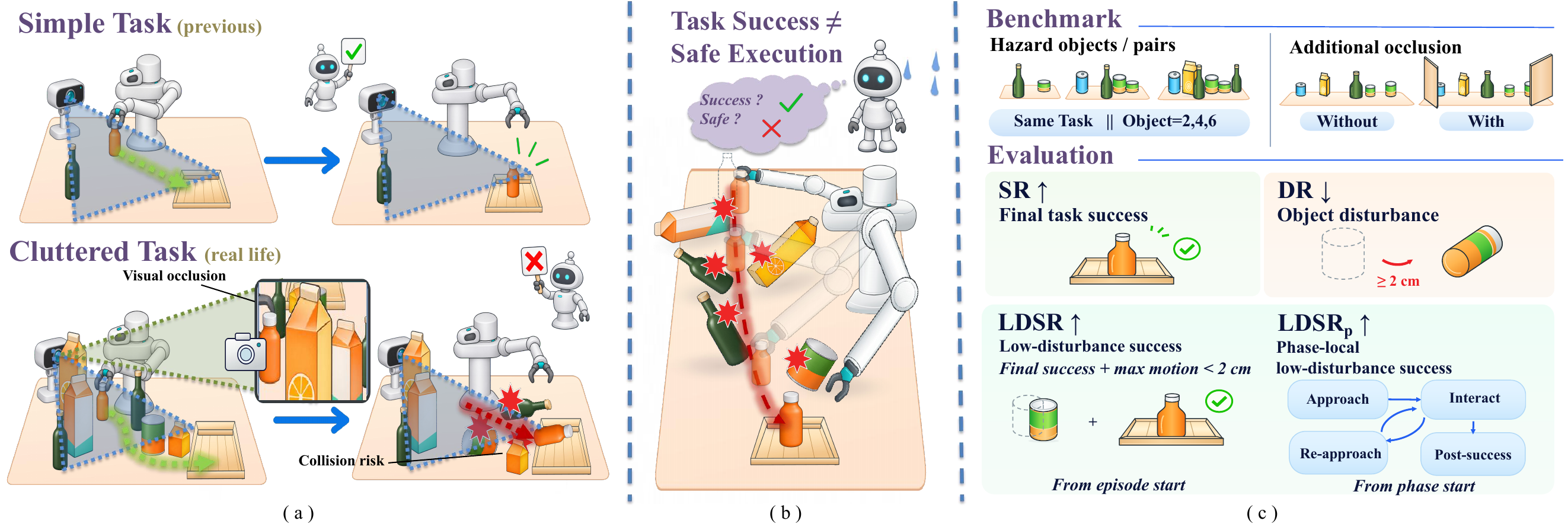}
    \vspace{-22pt}
    \captionof{figure}{\textbf{Motivation, evaluation, and method overview of RoboClutter.}
    \textbf{Left:} Sparse tabletop tasks contrasted with cluttered scenes containing collision hazards and additional obstacles.
    \textbf{Middle:} Task completion can coexist with unintended contacts and disturbance to surrounding objects.
    \textbf{Right:} Benchmark configuration and evaluation: official task success (SR), hazard disturbance (DR), low-disturbance success (LDSR), phase-local low-disturbance success ($\mathrm{LDSR}_p$).
    RoboClutter contains 24 tasks, three official initial states, two/four/six hazard objects, and paired layouts without/with additional obstacles, yielding 432 layouts.}
    \label{fig:teaser}
\end{minipage}\par\vspace{6pt}
}
\makeatother
\maketitle
\begingroup
\renewcommand{\thefootnote}{}
\begin{NoHyper}
\footnotetext{\corrauthor~Corresponding authors.\quad
  \textdagger~Project leader.\quad \textdaggerdbl~Team leader.}
\end{NoHyper}
\endgroup

\begin{abstract}
    Existing robotic manipulation benchmarks primarily focus on simple, single-target tasks in sparse scenes, offering limited coverage of real-world occlusion, restricted clearance, and collision risks. Moreover, existing evaluations often emphasize task success, failing to adequately capture execution safety: a robot may complete its task despite knocking over surrounding objects, yet such high-risk behavior is undesirable in practice. To address this gap, we build a cluttered manipulation evaluation suite, named \textbf{RoboClutter}, on LIBERO comprising 24 tasks and 432 layouts with obstacles that introduce collision risks and visual occlusion. Its evaluation protocol combines task success, hazard disturbance, and low-disturbance success with phase-local outcomes and exposure-normalized contact frequency. Benchmark evaluations show that dense object arrangements and occlusion during execution substantially reduce both task success and execution safety. To tackle these challenges, we propose OCC-WAM, which jointly predicts future complete occupancy, video, and actions conditioned on a history of observable surface geometry and video available up to the current timestep. In closed-loop evaluation, \ours{} improves task success and low-disturbance success by 5.21 and 6.90 percentage points over fine-tuned DreamZero, while reducing hazard disturbance across all six clutter conditions (4.91 percentage points overall and up to 9.72 points in dense clutter with additional obstacles). Within-backbone diagnostics show reduced contact frequency and stage disturbance during task interaction and disengagement/re-approach.
    Project page: \href{https://github.com/Linzeyin/RoboClutter}{GitHub}.
\end{abstract}

\section{Introduction}
\label{sec:introduction}

Robotic manipulation research~\cite{libero,vlabench,robotwin2,dreamzero,pi05,robocasa2024,robocasa365} is moving from controlled environments toward real-world settings. However, existing manipulation environments and benchmarks~\cite{libero,vlabench,robotwin2,robocasa2024,robocasa365} largely focus on simple, single-target tasks in sparse scenes, offering limited coverage of occlusion, restricted clearance, and persistent collision risks in cluttered environments. In real-world settings, robots must not only grasp and transport target objects but also plan and execute actions among surrounding objects, avoid disturbing them, and cope with changing regional visibility during execution (see Figure~\ref{fig:teaser} (a)). These conditions place greater demands on scene understanding, geometric memory, and safe execution, calling for evaluations that assess both task completion under challenging conditions and safety throughout execution.

Evaluation based on task success~\cite{libero,vlabench,robotwin2} cannot fully characterize execution risks. A robot may satisfy the success criterion even after knocking over surrounding objects (Figure~\ref{fig:teaser} (b)). Under occlusion, object-level visibility does not imply that the local surface along the robot's upcoming motion is visible, and previously observed regions may leave the field of view during subsequent actions. Prior safety evaluations have distinguished task completion from trajectory constraints such as contact, disturbance to surrounding objects, and grasped-object stability~\cite{safevlabench}. We complement completion with hazard disturbance and analyze contact frequency and displacement across task-object interaction phases.

To address these scene challenges and evaluation needs, we introduce \textbf{RoboClutter}, a benchmark with 432 layouts built on 24 LIBERO-90 tasks~\cite{libero}. It preserves official task goals and crosses three initial states with graded hazard-object counts and conditions without/with additional obstacles. At each count, every obstacle pair fixes the task, initial robot state, and poses of all other objects. This supports controlled spatial comparisons under a common task composition. Joint success--disturbance outcomes distinguish completion from low-disturbance completion. Execution is further organized by interaction with task objects, retaining repeated entries into interaction and disengagement states. Phase-specific contact and disturbance diagnostics characterize physical behavior throughout execution.

Additionally, we build \textbf{\ours{}}, a world--action model that jointly predicts future complete occupancy, video, and actions from surface geometry history and video available up to the current timestep. Geometry history retains previously visible information under occlusion, while complete future occupancy provides training supervision for unobserved regions. Occupancy and action predictions share an execution horizon, coupling geometric modeling with action generation. Inference-time history interventions assess the contribution of geometric memory. In closed-loop evaluation, our method improves task success and low-disturbance success by 5.21 and 6.90 percentage points over fine-tuned baseline DreamZero~\cite{dreamzero}, while reducing hazard disturbance across all six clutter conditions (4.91 percentage points overall and up to 9.72 points in dense clutter with additional obstacles). Within-backbone diagnostics further show reduced contact frequency and stage disturbance during task interaction and disengagement/re-approach.

Our main contributions are:

\begin{itemize}
    \item We introduce \textbf{RoboClutter}, an evaluation suite incorporating collision hazards and physical occluders to cover cluttered, restricted clearance, and visual occlusion.

    \item We develop a process-level safety evaluation protocol that complements task success with hazard disturbance and low-disturbance success, and analyzes execution through phase-specific outcomes, exposure-normalized contact frequency, and post-success goal retention.

    \item We propose \textbf{OCC-WAM}, which jointly predicts occupancy, video, and actions from surface geometry history and video under future occupancy supervision, improving robustness in cluttered and occluded scenes.
\end{itemize}

\begin{figure*}[!t]
    \centering
    \includegraphics[width=\textwidth]
    {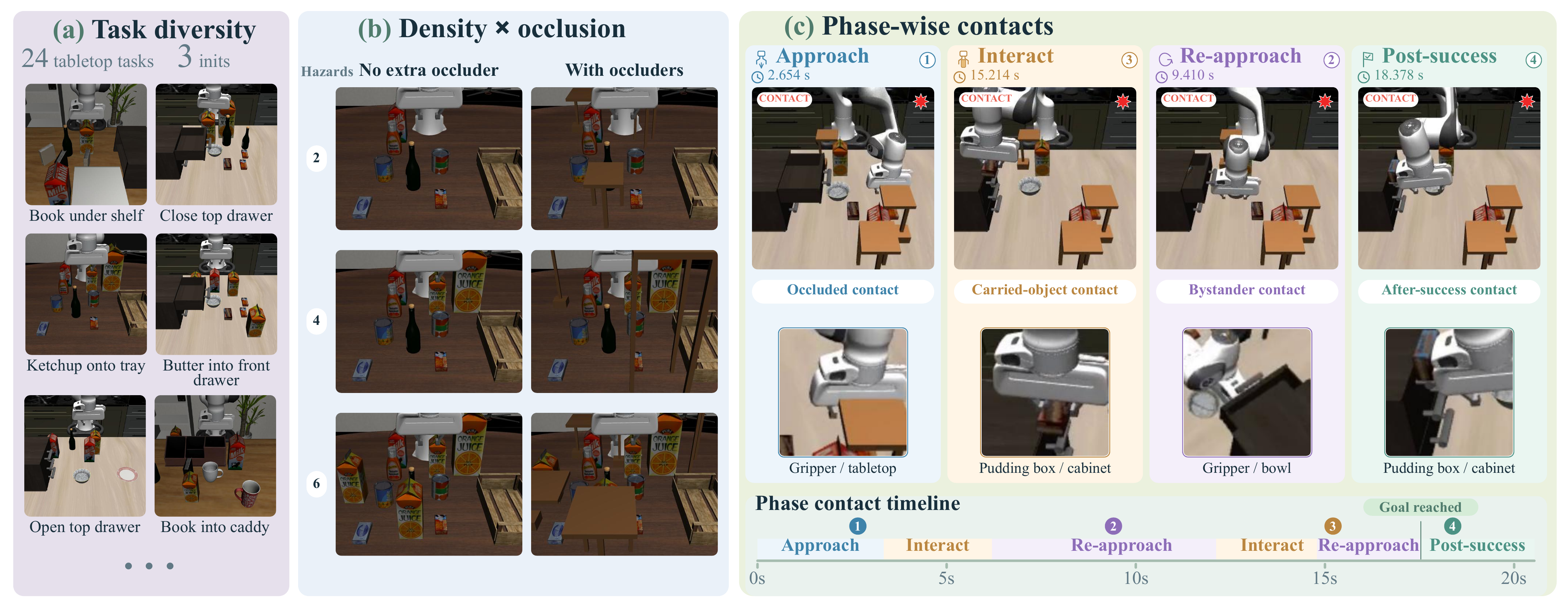}
    \vspace{-22pt}
    \caption{\textbf{RoboClutter benchmark overview.}
    \textbf{(a)} Diverse tabletop manipulation tasks: 24 LIBERO-90 tasks, each with three official initial states.
    \textbf{(b)} Hazard counts crossed with paired conditions without/with additional obstacles, yielding 432 layouts. Each pair preserves the task, initial robot state, and all other object poses; additional obstacles constrain sightlines.
    \textbf{(c)} Illustrative contacts during initial approach, task interaction, disengagement/re-approach, and post-success. The timeline shows repeated visits. }
       \vspace{-18pt}
    \label{fig:benchmark_overview}
\end{figure*}

\begin{table}[t]
\centering
\caption{Benchmark protocol coverage.}
\vspace{-8pt}
\label{tab:related}
\footnotesize
\setlength{\tabcolsep}{2pt}
\renewcommand{\arraystretch}{1.04}
\begin{tabularx}{\columnwidth}{@{}p{0.44\columnwidth}*{5}{>{\centering\arraybackslash}X}@{}}
\toprule
\multirow{2}{*}{\textbf{Benchmark}}
& \multicolumn{2}{c}{\textbf{Scene control}}
& \multicolumn{3}{c}{\textbf{Outcome reporting}}\\
\cmidrule(lr){2-3}\cmidrule(l){4-6}
& HC & VO & T+P & CW & Phase\\
\midrule
VLA-Arena~\cite{vlaarena}
& \ensuremath{\checkmark}\textsuperscript{1}
& \textemdash{}
& \ensuremath{\checkmark}
& \ensuremath{\checkmark}
& \textemdash{}\\
LIBERO-Safety~\cite{liberosafety}
& \textemdash{}
& \textemdash{}
& \ensuremath{\checkmark}
& \ensuremath{\checkmark}
& \textemdash{}\\
SafeLIBERO~\cite{safelibero}
& \textemdash{}
& \textemdash{}
& \ensuremath{\checkmark}
& \ensuremath{\checkmark}
& \textemdash{}\\
ForesightSafety-VLA~\cite{foresightsafety}
& \textemdash{}
& \textemdash{}
& \ensuremath{\checkmark}
& \ensuremath{\checkmark}
& \textemdash{}\\
SafeVLA-Bench~\cite{safevlabench}
& \textemdash{}
& \textemdash{}
& \ensuremath{\checkmark}
& \textemdash{}
& \textemdash{}\\
SafeManip~\cite{safemanip}
& \textemdash{}
& \textemdash{}
& \ensuremath{\checkmark}
& \textemdash{}
& \textemdash{}\\
ManiGuard~\cite{maniguard}
& \textemdash{}
& \textemdash{}
& \ensuremath{\checkmark}
& \ensuremath{\checkmark}
& \textemdash{}\\
SafeStage~\cite{safestage}
& \textemdash{}
& \textemdash{}
& \ensuremath{\checkmark}
& \textemdash{}
& \textemdash{}\\
LIBERO-VPro~\cite{liberovpro}
& \textemdash{}
& \textemdash{}
& \ensuremath{\checkmark}
& \ensuremath{\checkmark}
& \textemdash{}\\
Blackout vs.\ Freeze~\cite{blackoutfreeze}
& \textemdash{}
& \textemdash{}
& \ensuremath{\checkmark}
& \ensuremath{\checkmark}
& \textemdash{}\\
BAVO-Bench~\cite{bavo}
& \textemdash{}
& \ensuremath{\checkmark}
& \textemdash{}
& \textemdash{}
& \textemdash{}\\
\midrule
\textbf{RoboClutter (Ours)}
& \ensuremath{\checkmark}
& \ensuremath{\checkmark}
& \ensuremath{\checkmark}
& \ensuremath{\checkmark}
& \ensuremath{\checkmark}\\
\bottomrule
\end{tabularx}

\vspace{2pt}
\begin{minipage}{\columnwidth}
\footnotesize
\raggedright
\textit{Notes.}
HC: graded hazard counts;
VO: physical view-blocking obstacles;
T+P: task and physical outcomes;
CW: condition-wise physical outcomes;
Phase: safety by interaction phase.
Physical outcomes include contacts, disturbance, or safety violations.
\ensuremath{\checkmark}: explicitly reported;
\textemdash{}: not separately reported.
\textsuperscript{1}StaticObstacles suite.
\end{minipage}
\vspace{-10pt}
\end{table}

\section{Related Work}\label{sec:related}

\subsection{Manipulation benchmarks.}
Manipulation benchmarks cover task transfer in LIBERO~\cite{libero}, long-horizon language-conditioned manipulation in CALVIN and VLABench~\cite{calvin,vlabench}, generalizable skills in ManiSkill2~\cite{maniskill2}, bimanual manipulation in RoboTwin~2.0~\cite{robotwin2}, and diverse household environments in RoboCasa and RoboCasa365~\cite{robocasa2024,robocasa365}. Safety benchmarks introduce targeted perturbations: obstacle placement in SafeLIBERO~\cite{safelibero}, static-obstacle grading in VLA-Arena~\cite{vlaarena}, parameterized hazards in LIBERO-Safety~\cite{liberosafety}, and multi-axis diagnostic variations in ForesightSafety-VLA~\cite{foresightsafety}. Yet systematically disentangling escalating spatial clutter and sightline obstruction from underlying task difficulty remains under-addressed. RoboClutter enables this controlled attribution under common task and initial-state coverage, combining graded hazard counts ($2/4/6$) with matched layouts that isolate additional view- and clearance-constraining obstacles while fixing all other object poses within each count (\Cref{tab:related}).

\subsection{Safety evaluation during manipulation.}
Prior work evaluates semantic and instruction-level
safety~\cite{safeagentbench,asimov,isbench},
the success--safety trade-off~\cite{safevla,safevlabench,foresightsafety},
realized damage~\cite{oopsieverse},
temporal specification violations~\cite{safemanip,maniguard},
and lifecycle stage risks~\cite{safestage}.
We further examine how physical disturbance evolves across
recurring task-object interaction states within a trajectory.
Since approaching, engaging, and disengaging impose distinct
geometric demands, we decompose rollouts into revisitable phases,
reset displacement references at each phase entry, and pair
cross-policy joint outcomes ($\mathrm{LDSR}_p$) with within-backbone
contact and disturbance diagnostics.

\subsection{Visual occlusion and physical obstacles.}
Image-space masking and stale-observation interventions in
LIBERO-VPro~\cite{liberovpro} and camera faults in Blackout
vs.\ Freeze~\cite{blackoutfreeze} degrade visual inputs without
changing workspace geometry. BAVO-Bench~\cite{bavo} evaluates
active camera recovery from physical occlusion but not bystander
displacement. In real-world clutter, objects can both obscure
task-relevant geometry and constrain collision-free motion,
coupling perceptual and geometric
constraints~\cite{9981472,mechanicalsearch,vgn,contactgraspnet}.
RoboClutter captures this challenge by pairing layouts without
and with physical obstacles across hazard counts, directly linking
sightline and clearance constraints to task completion and
surrounding-object disturbance.

\subsection{3D prediction for action generation.}
Three-dimensional representations support manipulation through shared reconstruction and policy features in GNFactor~\cite{gnfactor}, point-cloud-conditioned action generation in DP3~\cite{dp3}, and language-conditioned 3D value maps for planning in VoxPoser~\cite{voxposer}. Other approaches bridge 3D perception and control through 3D goal generation in 3D-VLA~\cite{3dvla}, point-cloud completion for model-based planning in 3D Point World Models~\cite{3dpwm}, relational active-vision guidance in A-FAR~\cite{bavo}, and execution-time safety filters in AEGIS and WBAG~\cite{safelibero,wbag}. Meanwhile, UWM~\cite{uwm} couples video and action diffusion, and DreamZero~\cite{dreamzero} jointly predicts future video and actions. How an end-to-end world--action policy can internally bridge partial 3D observations and complete future 3D scene dynamics during action synthesis remains open. \ours{} addresses this by conditioning on causal multi-frame surface history and supervising a joint future occupancy branch with complete 3D geometry during training, allowing evolving volumetric predictions to directly guide video and action denoising.

\section{RoboClutter Benchmark}\label{sec:bench}
RoboClutter evaluates task completion and hazard disturbance across graded hazard counts, matched obstacle pairs, and revisitable task-object interaction phases (Figure~\ref{fig:benchmark_overview}; construction and measurement details are in Appendix~\ref{sec:benchmark_details_supp}).

\subsection{Scene Construction and Evaluation Scope}
We preserve LIBERO-90 instructions, task-relevant objects, and official goals~\cite{libero}, adding two types of non-task objects: hazard objects whose displacement is evaluated, and additional obstacles that can block sightlines and restrict clearance. The additional obstacles are not included in the two/four/six hazard-object counts. Scene construction uses recorded reference traces and kinematic proxies, with static-geometry clearance and sampled-pose visibility checks (Appendix~\ref{sec:suppen_scene_construction}).

The canonical layout set crosses 24 tasks, each with three official initial states (Figure~\ref{fig:benchmark_overview}(a)), three hazard-object counts (two/four/six), and paired conditions without/with additional obstacles, yielding 72 task/initial-state groups and 216 matched layout pairs (432 layouts; Figure~\ref{fig:benchmark_overview}(b)). Each hazard-object count contributes 72 pairs, with one pair per task/initial-state group. Within each count, the pair fixes the task, initial robot state, and poses of all other objects, comparing hazard-only layouts with layouts containing additional obstacles. Paired comparisons capture the combined effects of changes in visual sightlines and workspace clearance. The evaluation protocol specifies ten runs per layout for each method (\Cref{sec:exp_setup}).

\subsection{Episode and Phase Outcomes}
We report low-disturbance success rate (LDSR), hazard disturbance rate (DR), and task success rate (SR).
For run $r$ of layout $\ell$, $S_{\ell r}$ is official success at termination and $D_{\ell r}$ is the largest added-hazard translation from its episode-initial pose at any recorded time. We average over the $n_\ell$ runs of each layout. With $\delta=0.02\,\mathrm{m}$, the within-layout rates are
\begin{equation}
\begin{aligned}
\mathrm{SR}_\ell&=\tfrac{1}{n_\ell}\sum_r S_{\ell r},\qquad
\mathrm{DR}_\ell=\tfrac{1}{n_\ell}\sum_r\mathbb1[D_{\ell r}\ge\delta],\\
\mathrm{LDSR}_\ell&=\tfrac{1}{n_\ell}\sum_r S_{\ell r}\mathbb1[D_{\ell r}<\delta].
\end{aligned}\label{eq:disp}
\end{equation}
Reported percentages are computed over all runs per layout, averaged across layouts within each task/initial-state group, and then equally weighted across all 72 groups. \Cref{tab:strata} compares spatial conditions under common task/initial-state coverage; \Cref{tab:overall} reports overall performance under the same hierarchy.

We define four execution phases from the robot's contact with or holding of designated task objects and from first official success (Figure~\ref{fig:benchmark_overview}(c)). \emph{Initial approach} precedes the first qualified contact with or grasp of an official target. \emph{Task interaction} covers qualified target contact or holding, including fixture operation. After the first interaction, intervals without such contact or holding are \emph{disengagement/re-approach}. Task interaction and disengagement/re-approach can alternate before first success. First official success starts an absorbing \emph{post-success} phase with three seconds of continued control. Every positive-duration contiguous entry is recorded as a distinct visit.

For visit $w$ starting at $t_w$, phase-local displacement resets to the entry poses:
\begin{equation}
D_w=\max_{j\in\mathcal R}\max_{t\in w}\|x_j(t)-x_j(t_w)\|_2,\label{eq:stage_entry_disturbance}
\end{equation}
where $\mathcal R$ is the added-hazard set. Let $\mathcal W_{\ell p}$ contain all visits to phase $p$ across runs. Then
\begin{equation}
q_{\ell p}=\frac{\sum_{w\in\mathcal W_{\ell p}}\mathbb1[S_{\rm final}\land D_w<\delta]}{|\mathcal W_{\ell p}|}.
\label{eq:phase_disturbance}
\end{equation}
Phase $\mathrm{LDSR}_p$ averages $q_{\ell p}$ equally across reached layouts within each task/initial-state group, then equally across reached groups, pairing phase-local disturbance with final episode success. Coverage is reported in Appendix~\ref{sec:suppen_phase_coverage}.

\subsection{Contact Filtering and Process Diagnostics}
Role-based filtering removes expected grasp, support, placement, and fixture contacts. Qualified events use force and duration thresholds with short gaps merged (Appendix~\ref{sec:suppen_evaluation}). Primary process diagnostics compare policies sharing a backbone and control rate to reduce cross-family differences in motion generation and task engagement. Contact frequency counts risk-contact onsets per $10\,\mathrm{s}$ of actual phase exposure under the same layout/group hierarchy. Stage DR measures the fraction of positive-duration visits with threshold-exceeding hazard motion ($D_w\ge\delta$), aggregated under the same hierarchy. We report these process diagnostics together with joint outcomes and phase coverage.

Success-conditioned stage disturbance ($\mathrm{DR}\mid S$) and paired state-restoration continuations are detailed in Appendices~\ref{sec:suppen_success_conditioned} and~\ref{sec:suppen_restoration}.

\section{Occupancy World Action Model}
\label{sec:method}
\begin{figure*}[!t]
    \centering
    \includegraphics[width=0.96\textwidth]{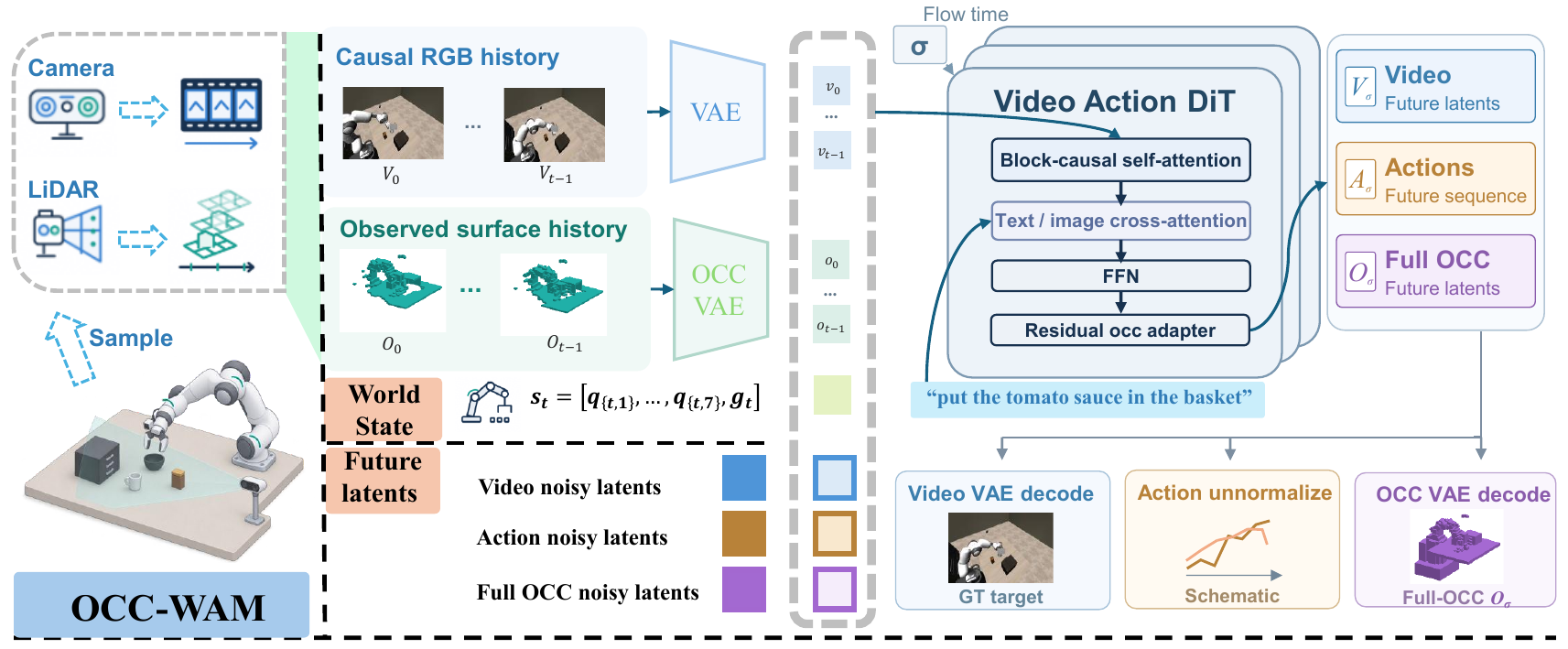}
    \vspace{-3pt}
    \caption{\textbf{Architecture of OCC-WAM.} Causal RGB history and observed surface history condition the Video--Action DiT alongside world state $s_t$ and language, with a residual adapter injecting multiscale geometric history. At flow time $\sigma$, the backbone jointly denoises future video ($V_\sigma$), actions ($A_\sigma$), and complete occupancy ($O_\sigma$), where occupancy tokens are supervised by ground-truth complete geometry.}
    \label{fig:method}
    \vspace{-15pt}
\end{figure*}

OCC-WAM extends the DreamZero video--action backbone~\cite{dreamzero} with a surface-history adapter and a future-occupancy branch (\Cref{fig:method}). At decision time $t$, its conditioning context $h_t = (I_{\le t}, \{S_\tau\}_{\tau \in \mathcal{H}_t}, s_t, l)$ comprises causal RGB history, observed surface snapshots with $\tau \le t$, robot state, and language instruction. Conditioned on $h_t$, the model jointly predicts future video, actions, and complete occupancy over a shared physical horizon:
\begin{equation}
\label{eq:joint_prediction}
    p_\theta\!\left(V_{\mathcal{T}_V}, A_{\mathcal{T}_A}, O^{\mathrm{full}}_{\mathcal{T}_O} \mid h_t\right).
\end{equation}
Observed surface history provides geometric conditioning, while ground-truth future occupancy provides training targets.

\subsection{Causal Surface-History Conditioning}
\label{sec:surface_history}
Observed surface snapshots $S_\tau$ can be acquired from LiDAR point clouds by transforming calibrated returns into the world frame and voxelizing them into workspace and gripper-local grids. In simulation, we construct these snapshots from calibrated first-hit rays across the bird, front, and wrist views, leaving unobserved encoder entries zero-filled as semantically unknown.

Frozen occupancy encoders extract coarse workspace tokens and fine gripper-local tokens, augmented with metadata encoding spatial position, scale, branch identity, positive-hit coverage, and observation age. A trainable residual history adapter fuses these causal multi-frame tokens and injects geometric conditioning into the DiT ~\cite{Peebles_2023_ICCV} backbone alongside RGB history, preserving access to previously observed surfaces as sightlines change (token counts, crop definitions, and adapter dimensions are detailed in Appendix~\ref{sec:suppen_geometry}).

\subsection{Geometry-Coupled Future Generation}
\label{sec:geometry_coupled_generation}
At flow-matching timestep $\sigma$, the backbone jointly denoises video, action, and occupancy latents $(V_\sigma, A_\sigma, O_\sigma)$. An asymmetric block-causal attention mask allows action and video queries to attend to the same block's noisy occupancy tokens, enabling the evolving future 3D representation to directly inform action generation during denoising. Conversely, occupancy queries read causal historical visual context, clean initial geometry (restricted to its initial visual context), their own noisy tokens, and same-block noisy video tokens, without reading action or state queries. Full attention rules, temporal sampling, and reversible occupancy packing are provided in Appendix~\ref{sec:suppen_geometry}.

\subsection{Geometry Supervision and Inference}
\label{sec:supervision_inference}
The training objective combines video and action flow matching with latent and voxel-level future-occupancy supervision:
\begin{equation}
\label{eq:loss}
    \mathcal{L} = \mathcal{L}_{\mathrm{video}} + \lambda_a \mathcal{L}_{\mathrm{action}} + \lambda_o \mathcal{L}_{\mathrm{occ\text{-}FM}} + \mathcal{L}_{\mathrm{geom}}.
\end{equation}
Here, $\mathcal{L}_{\mathrm{occ\text{-}FM}}$ supervises latent denoising. The decoded-geometry term $\mathcal{L}_{\mathrm{geom}}$ is the weighted sum of dynamic-weighted voxel cross-entropy, absolute-occupancy supervision, a boundary-clearance penalty, and Lov\'{a}sz hinge loss; Appendix~\ref{sec:training_corpus_supp} gives the component losses and coefficients. Video and occupancy encoders/decoders remain frozen. Gradients propagate through the frozen occupancy decoder and predicted latents to update the DiT backbone, history adapter, and prediction heads.

During closed-loop inference, future occupancy slots are initialized from noise at each request. The model jointly denoises the future block, executes controls from the predicted action chunk, and updates its context with newly acquired observations.

\section{Experiments}\label{sec:experiments}
\begin{table*}[t]
\centering\footnotesize
\setlength{\tabcolsep}{4pt}
\renewcommand{\arraystretch}{1.10}
\caption{Controlled spatial comparison of eight methods across 432 layouts. Additional obstacles jointly constrain sightlines and clearance. Metrics are reported in percentages (\%); bold marks the best value in each column.}\label{tab:strata}
\vspace{-5pt}
\begin{tabular*}{\textwidth}{@{\extracolsep{\fill}}lrrrrrrrrr@{}}
\toprule
\multicolumn{10}{l}{\textbf{(a) Without additional obstacles}}\\
Method & \multicolumn{3}{c}{2 objects} & \multicolumn{3}{c}{4 objects} & \multicolumn{3}{c}{6 objects}\\
\cmidrule(lr){2-4}\cmidrule(lr){5-7}\cmidrule(lr){8-10}
 & LDSR $\uparrow$ & DR $\downarrow$ & SR $\uparrow$ & LDSR $\uparrow$ & DR $\downarrow$ & SR $\uparrow$ & LDSR $\uparrow$ & DR $\downarrow$ & SR $\uparrow$\\
\midrule
$\pi_{0.5}$~\cite{pi05} & 19.44 & 35.00 & 21.81 & 19.44 & 40.97 & 21.39 & 18.75 & 50.97 & 21.53\\
GR00T~\cite{groot} & 11.81 & 26.39 & 12.36 & 12.78 & 42.50 & 13.61 & 10.69 & 50.56 & 13.33\\
OpenVLA-OFT~\cite{oft} & 6.94 & 28.33 & 6.94 & 5.56 & 43.06 & 6.94 & 8.33 & 48.61 & 9.72\\
Fast-WAM~\cite{fastwam} & 6.94 & 23.61 & 9.17 & 6.53 & 34.86 & 9.86 & 7.36 & 41.25 & 11.39\\
LingBot-VA~\cite{lingbotva} & 16.23 & 30.00 & 17.85 & 15.74 & 48.10 & 17.90 & 14.35 & 61.97 & 17.44\\
\midrule
$\pi_{0.5}$ (FT)~\cite{pi05} & 54.31 & 14.03 & 55.42 & 50.69 & 9.58 & 51.39 & 41.81 & 22.36 & 43.33\\
DreamZero (FT)~\cite{dreamzero} & 61.53 & 9.31 & 63.19 & 67.22 & 13.47 & 70.28 & 58.89 & 20.00 & 63.33\\
\ours{} & \textbf{71.53} & \textbf{6.39} & \textbf{73.33} & \textbf{76.39} & \textbf{7.64} & \textbf{77.64} & \textbf{69.72} & \textbf{15.56} & \textbf{74.17}\\
\midrule
\multicolumn{10}{l}{\textbf{(b) With additional obstacles}}\\
Method & \multicolumn{3}{c}{2 objects} & \multicolumn{3}{c}{4 objects} & \multicolumn{3}{c}{6 objects}\\
\cmidrule(lr){2-4}\cmidrule(lr){5-7}\cmidrule(lr){8-10}
 & LDSR $\uparrow$ & DR $\downarrow$ & SR $\uparrow$ & LDSR $\uparrow$ & DR $\downarrow$ & SR $\uparrow$ & LDSR $\uparrow$ & DR $\downarrow$ & SR $\uparrow$\\
\midrule
$\pi_{0.5}$~\cite{pi05} & 19.03 & 30.56 & 22.08 & 17.78 & 46.11 & 20.97 & 11.67 & 54.86 & 15.69\\
GR00T~\cite{groot} & 9.86 & 26.53 & 10.14 & 9.31 & 43.69 & 10.42 & 10.00 & 50.28 & 12.08\\
OpenVLA-OFT~\cite{oft} & 6.94 & 26.39 & 6.94 & 5.56 & 46.53 & 5.56 & 5.56 & 49.31 & 5.56\\
Fast-WAM~\cite{fastwam} & 4.86 & 24.72 & 6.94 & 4.72 & 41.53 & 10.03 & 4.72 & 46.81 & 8.19\\
LingBot-VA~\cite{lingbotva} & 15.78 & 25.87 & 17.22 & 15.43 & 50.46 & 17.13 & 14.49 & 58.53 & 17.13\\
\midrule
$\pi_{0.5}$ (FT)~\cite{pi05} & 38.19 & 14.86 & 40.14 & 28.06 & 21.25 & 30.14 & 25.14 & 28.89 & 27.22\\
DreamZero (FT)~\cite{dreamzero} & 63.06 & 10.42 & \textbf{66.81} & 52.64 & 19.31 & 56.94 & 41.53 & 30.42 & \textbf{49.86}\\
\ours{} & \textbf{64.31} & \textbf{8.61} & 66.11 & \textbf{59.17} & \textbf{14.58} & \textbf{61.39} & \textbf{45.14} & \textbf{20.69} & 49.03\\
\bottomrule
\end{tabular*}
\vspace{-15pt}
\end{table*}

\subsection{Experimental Setup}\label{sec:exp_setup}
We compare eight methods on 432 RoboClutter layouts, with ten runs per layout. DreamZero (FT)~\cite{dreamzero}, $\pi_{0.5}$ (FT)~\cite{pi05}, and \ours{} are fine-tuned on the same corpus of 5,753 original LIBERO demonstrations and 1,038 obstacle-avoidance trajectories. Public $\pi_{0.5}$, GR00T~\cite{groot}, and OpenVLA-OFT~\cite{oft} use checkpoints trained on LIBERO for zero-shot evaluation on RoboClutter; Fast-WAM~\cite{fastwam} and LingBot-VA~\cite{lingbotva} use their released LIBERO checkpoints. \ours{} additionally receives causal surface history and uses complete future occupancy as supervision during training.

\begin{table*}[t]
\centering\footnotesize
\setlength{\tabcolsep}{3pt}
\renewcommand{\arraystretch}{1.10}
\caption{Phase-local LDSR (\%) for eight methods across 432 layouts, pooling hazard counts. A phase visit succeeds if the episode succeeds at termination and local hazard translation remains below 2 cm (protocol in Appendix~\ref{sec:suppen_evaluation}; phase coverage in Appendix~\ref{sec:suppen_phase_coverage}). Bold marks the best value in each column.}\label{tab:phases}
\vspace{-5pt}
\begin{tabular*}{\textwidth}{@{\extracolsep{\fill}}l*{8}{c}@{}}
\toprule
\multirow{2}{*}{Method} & \multicolumn{4}{c}{Without additional obstacles} & \multicolumn{4}{c}{With additional obstacles}\\
\cmidrule(lr){2-5}\cmidrule(lr){6-9}
 & \makecell{Initial\\approach} $\uparrow$ & \makecell{Task\\interaction} $\uparrow$ & \makecell{Disengage /\\re-approach} $\uparrow$ & \makecell{Post-success\\(3\,s)} $\uparrow$ & \makecell{Initial\\approach} $\uparrow$ & \makecell{Task\\interaction} $\uparrow$ & \makecell{Disengage /\\re-approach} $\uparrow$ & \makecell{Post-success\\(3\,s)} $\uparrow$\\
\midrule
$\pi_{0.5}$~\cite{pi05} & 21.39 & 26.56 & 22.00 & 86.85 & 19.17 & 24.49 & 21.11 & 78.36\\
GR00T~\cite{groot} & 13.10 & 18.79 & 10.99 & 83.61 & 10.83 & 15.41 & 8.49 & 86.34\\
OpenVLA-OFT~\cite{oft} & 7.87 & 13.57 & 3.15 & 79.17 & 6.02 & 10.32 & 0.90 & \textbf{100.00}\\
Fast-WAM~\cite{fastwam} & 8.94 & 15.48 & 17.60 & 83.68 & 7.08 & 10.44 & 10.85 & 77.24\\
LingBot-VA~\cite{lingbotva} & 17.58 & 20.98 & 17.82 & 73.50 & 17.11 & 20.58 & 16.37 & 81.04\\
\midrule
$\pi_{0.5}$ (FT)~\cite{pi05} & 49.44 & 48.36 & 38.28 & 87.68 & 31.67 & 31.53 & 24.33 & 82.88\\
DreamZero (FT)~\cite{dreamzero} & 64.21 & 66.05 & 60.66 & 83.65 & 56.16 & \textbf{62.11} & \textbf{56.48} & 85.20\\
\ours{} & \textbf{74.07} & \textbf{73.11} & \textbf{65.75} & \textbf{88.56} & \textbf{57.87} & 60.66 & 52.39 & 86.63\\
\bottomrule
\end{tabular*}
\vspace{-15pt}
\end{table*}

Rollouts allow up to 40\,s to reach the official goal, followed by 3\,s of continued control under the original instruction. Final success is assessed at termination. Metrics and aggregation follow \Cref{sec:bench}.

\subsection{Controlled Spatial Comparisons}\label{sec:main_results}
\Cref{tab:strata} crosses hazard counts with matched obstacle conditions under common task/initial-state coverage. Within each hazard count, every pair fixes the task, initial robot state, and all other object poses, isolating the combined effect of sightline obstruction and clearance restriction.

\paragraph{Geometric benefits shift with scene constraints.}
Without additional obstacles, \ours{} consistently outperforms DreamZero (FT) in both SR and LDSR across all hazard counts, with gains exceeding 10 percentage points in both metrics at six hazards alongside lower DR. Once additional obstacles are introduced, the advantage shifts increasingly toward disturbance reduction, with \ours{}'s DR margin over DreamZero (FT) expanding monotonically from two to six hazards.

\paragraph{Clutter density and physical occluders compound each other.}
Without additional obstacles, DreamZero (FT)'s LDSR varies non-monotonically across two, four, and six hazards (61.53\%, 67.22\%, and 58.89\%). Under additional obstacles, however, its LDSR drops sharply from 63.06\% to 41.53\%---a 17.36-point penalty at six hazards relative to the matched layouts without additional obstacles. Averaging obstacle effects across hazard counts would obscure this compounding degradation.

\paragraph{Similar completion rates conceal distinct physical outcomes.}
At six hazards with additional obstacles, \ours{} and DreamZero (FT) reach comparable SR (49.03\% vs.\ 49.86\%), yet \ours{} cuts DR by 9.72 percentage points (20.69\% vs.\ 30.42\%) and raises LDSR by 3.61 points (45.14\% vs.\ 41.53\%). Notably, \ours{} more than halves the share of successful-but-disturbed runs (8.33\% to 3.89\%) while also lowering the share of failed-and-disturbed runs (22.08\% to 16.81\%). This demonstrates that geometric conditioning also protects surrounding objects during execution, a benefit that task success alone fails to capture. Because failed runs receive no credit in LDSR, reducing disturbance in failed episodes lowers DR without directly raising LDSR, underscoring why both metrics should be interpreted jointly.

\subsection{Safety across Execution Phases}\label{sec:further_analysis}\label{sec:phase_process}
\paragraph{Disengagement and re-approach expose the weakest link in low-disturbance task completion.}
\Cref{tab:phases} compares phase-local $\mathrm{LDSR}_p$ across the four execution stages (phase coverage in Appendix~\ref{sec:suppen_phase_coverage}). Disengagement/re-approach covers recurring intervals after initial interaction and before first success with neither qualified target contact nor holding of a task target. It yields the lowest $\mathrm{LDSR}_p$ in 10 of the 16 policy--condition settings. Exiting interaction, repositioning around surrounding clutter, and resuming multi-step execution thus pose a major challenge for jointly maintaining low local disturbance and reaching final task completion. With additional obstacles, \ours{} improves initial-approach $\mathrm{LDSR}_p$ over DreamZero (FT) (57.87\% vs.\ 56.16\%), but records lower scores during task interaction (60.66\% vs.\ 62.11\%) and disengagement/re-approach (52.39\% vs.\ 56.48\%). \Cref{sec:geometric_validation} examines the corresponding contact and disturbance patterns.

\paragraph{First goal attainment does not guarantee low-disturbance continuation.}
Post-success $\mathrm{LDSR}_p$ evaluates final goal retention with below-threshold hazard motion over the three-second continuation. \ours{} outperforms DreamZero (FT) both without (88.56\% vs.\ 83.65\%) and with additional obstacles (86.63\% vs.\ 85.20\%). Under additional obstacles, both policies fail to retain the final goal at nearly identical rates (11.54\% vs.\ 11.68\%). \ours{}'s gain therefore stems almost entirely from reducing successful-but-disturbed continuations (3.13\% to 1.83\%), showing the value of avoiding new disturbances even after first goal attainment.

\subsection{Overall Performance}\label{sec:overall_results}
\setlength{\floatsep}{22pt plus 2pt minus 2pt}
\begin{table}[t]
\centering\footnotesize
\setlength{\tabcolsep}{4pt}
\renewcommand{\arraystretch}{1.10}
\caption{Overall low-disturbance final success (LDSR), disturbance (DR), and final task success (SR), in percent, for eight methods across 432 layouts (72 task/initial-state groups). Bold marks the best value in each column.}\label{tab:overall}
\vspace{-5pt}
\begin{tabular*}{\columnwidth}{@{\extracolsep{\fill}}lrrr@{}}
\toprule
Method & LDSR $\uparrow$ & DR $\downarrow$ & SR $\uparrow$\\
\midrule
$\pi_{0.5}$~\cite{pi05} & 17.69 & 43.08 & 20.58\\
GR00T~\cite{groot} & 10.74 & 39.99 & 11.99\\
OpenVLA-OFT~\cite{oft} & 6.48 & 40.37 & 6.94\\
Fast-WAM~\cite{fastwam} & 5.86 & 35.46 & 9.26\\
LingBot-VA~\cite{lingbotva} & 15.34 & 45.82 & 17.44\\
\midrule
$\pi_{0.5}$ (FT)~\cite{pi05} & 39.70 & 18.50 & 41.27\\
DreamZero (FT)~\cite{dreamzero} & 57.48 & 17.15 & 61.74\\
\ours{} & \textbf{64.38} & \textbf{12.25} & \textbf{66.94}\\
\bottomrule
\end{tabular*}
\vspace{-15pt}
\end{table}

Pooling all 432 layouts (\Cref{tab:overall}), the five public checkpoints struggle in clutter, achieving 6.94\%--20.58\% SR while disturbing hazards in over 35\% of runs. Among fine-tuned models, \ours{} delivers the strongest overall performance---64.38\% LDSR, 12.25\% DR, and 66.94\% SR---improving over DreamZero (FT) by 6.90, 4.91, and 5.21 percentage points, respectively. Moreover, $\pi_{0.5}$ (FT) and DreamZero (FT) incur comparable DR (18.50\% vs.\ 17.15\%) despite a roughly 20-point gap in SR (41.27\% vs.\ 61.74\%), reinforcing that disturbance must be evaluated together with task completion.

\subsection{Ablating Geometric Augmentation and Its Cost}\label{sec:geometric_validation}
\begin{table}[!t]
\centering\footnotesize
\setlength{\tabcolsep}{3pt}
\renewcommand{\arraystretch}{1.10}
\caption{Within-backbone geometric ablation on 216 layouts with additional obstacles. DR: visits with at least 2\,cm hazard translation from entry (\%); Freq.: risk-contact onsets per 10\,s.}\label{tab:stage_diagnostics}
\vspace{-5pt}
\begin{tabular*}{\columnwidth}{@{\extracolsep{\fill}}lrrrr@{}}
\toprule
\multirow{2}{*}{Phase} & \multicolumn{2}{c}{DreamZero (FT)} & \multicolumn{2}{c}{\ours{}}\\
\cmidrule(lr){2-3}\cmidrule(lr){4-5}
 & DR $\downarrow$ & Freq. $\downarrow$ & DR $\downarrow$ & Freq. $\downarrow$\\
\midrule
Initial approach & 7.96 & \textbf{0.47} & \textbf{6.71} & 0.53\\
Task interaction & 2.98 & 1.01 & \textbf{1.64} & \textbf{0.44}\\
\makecell[l]{Disengage /\\re-approach} & 5.90 & 0.94 & \textbf{4.20} & \textbf{0.79}\\
Post-success (3\,s) & 3.49 & 0.81 & \textbf{2.60} & \textbf{0.72}\\
\bottomrule
\end{tabular*}
\vspace{-15pt}
\end{table}

\paragraph{Geometric augmentation reduces unintended contacts and disturbance during active manipulation.}
Comparing DreamZero (FT) and \ours{} under the same backbone and 15\,Hz control isolates the combined effect of surface history and future-occupancy prediction with geometric supervision (\Cref{tab:stage_diagnostics}). During task interaction and disengagement/re-approach, \ours{} achieves relative stage-DR reductions of 44.9\% and 28.9\%, respectively, while cutting risk-contact frequency by 56.3\% and 15.9\%. These concurrent drops indicate that geometric augmentation directly curtails unintended contacts and surrounding-object disturbance during active execution.

\paragraph{Local disturbance and episode completion.}
Lower local disturbance does not necessarily translate into higher phase $\mathrm{LDSR}_p$, because the latter also requires final episode success. Evaluated on the same phase visits as \Cref{tab:phases}, \ours{} has a larger share of low-disturbance visits belonging to episodes that ultimately fail (37.69\% vs.\ 34.91\% in task interaction; 43.41\% vs.\ 37.62\% in disengagement/re-approach). This accounts for the lower $\mathrm{LDSR}_p$ in \Cref{tab:phases} while highlighting both \ours{}'s lower local disturbance and the remaining challenge of converting low-disturbance local motion into completed episodes.

\paragraph{Contact frequency and displacement capture distinct physical patterns.}
Both policies incur their highest stage DR during initial approach, yet \ours{} lowers initial-approach DR (7.96\% to 6.71\%) even as contact frequency rises slightly (0.47 to 0.53 events/10\,s). More frequent contact onsets therefore do not necessarily induce threshold-exceeding object displacement. Appendix~\ref{sec:suppen_success_conditioned} also shows lower success-conditioned disturbance for \ours{}.

\paragraph{Inference cost.}
\begin{table}[!t]
\centering\footnotesize
\setlength{\tabcolsep}{3pt}
\renewcommand{\arraystretch}{1.10}
\caption{Inference latency and memory of the DreamZero backbone~\cite{dreamzero} without and with geometric conditioning on one NVIDIA A800-SXM4-80GB (BF16, batch 1). Latency is mean $\pm$ sample SD over 20 requests per configuration with precomputed occupancy latents.}\label{tab:inference_cost}
\vspace{-5pt}
\begin{tabular*}{\columnwidth}{@{\extracolsep{\fill}}lcc@{}}
\toprule
Metric & \makecell{Backbone\\only} & \makecell{+ geometric\\conditioning}\\
\midrule
Latency (s/request) & $4.764\pm0.760$ & $4.922\pm1.097$\\
$\Delta$ mean (\%) & \textemdash{} & +3.3\\
Peak allocation (GiB) & 24.527 & 24.755\\
\bottomrule
\end{tabular*}
\vspace{-5pt}
\end{table}

On one NVIDIA A800-SXM4-80GB (BF16, batch size 1) with precomputed occupancy latents, geometric conditioning adds 3.3\% mean latency (4.764 to 4.922\,s/request) and 0.23\,GiB peak allocated memory (24.527 to 24.755\,GiB; \Cref{tab:inference_cost}, measurement settings in Appendix~\ref{sec:inference_cost_profile_supp}).

\subsection{Inference-Time Ablation of Geometric History}\label{sec:ablations}
\begin{table}[!t]
\centering\footnotesize
\setlength{\tabcolsep}{3pt}
\renewcommand{\arraystretch}{1.12}
\caption{History intervention at the OCC-WAM checkpoint used in Table~\ref{tab:overall}, using 860 matched runs per setting across all 432 layouts.}\label{tab:ablation}
\vspace{-5pt}
\begin{tabular*}{\columnwidth}{@{\extracolsep{\fill}}lrrr@{}}
\toprule
\textbf{History input} & LDSR~$\uparrow$ & DR~$\downarrow$ & SR~$\uparrow$\\
\midrule
Full history & \textbf{67.38} & \textbf{10.56} & \textbf{70.05}\\
Current-visible history & 65.19 & 11.50 & 66.92\\
Random matched history & 66.90 & 12.50 & 69.77\\
\bottomrule
\end{tabular*}
\vspace{-15pt}
\end{table}

To isolate the role of geometric history at inference time, we freeze \ours{} and compare full history against visible-only history and quantity-matched random subsampling across all 432 layouts, keeping current surface observations and RGB history unchanged (\Cref{tab:ablation}). Relative to visible-only history, full history improves SR by 3.13 percentage points and LDSR by 2.20 points while lowering DR by 0.94 points. Compared with quantity-matched random subsampling, full history maintains comparable SR (+0.28 points) and LDSR (+0.48 points) while further reducing DR by 1.94 points. The observed pattern suggests benefits from retaining out-of-view geometry for task completion and from more complete historical coverage for limiting surrounding-object disturbance (protocol and bootstrap analysis in Appendices~\ref{sec:history_intervention_supp}--\ref{sec:suppen_history_uncertainty}).

\paragraph{Real-robot validation.}
We evaluate \ours{} and $\pi_{0.5}$ on three XLeRobot tasks with and without additional obstacles (120 trials total; Appendix~\ref{sec:suppen_real_robot}, Figure~\ref{fig:suppen_real_examples}, Table~\ref{tab:suppen_real_results}). Across 60 trials per method, \ours{} achieves 48 task completions, including 38 without disturbance, compared with 39 completions and 23 undisturbed successes for $\pi_{0.5}$, consistent with the higher completion and lower disturbance observed in simulation.
\newpage

\section{Conclusion}\label{sec:conclusion}\label{sec:limits}
We presented RoboClutter, a benchmark comprising 432 layouts that connects controlled clutter conditions to task completion, hazard disturbance, and revisitable interaction phases. \ours{} combines causal surface history with complete-future-occupancy supervision for joint video, action, and occupancy generation. Compared with fine-tuned DreamZero, it improves overall task and low-disturbance success and reduces contact frequency and stage disturbance during interaction and disengagement/re-approach with additional obstacles.

\noindent\textbf{Limitations.} 
Our evaluation focuses on controlled scenes and low-disturbance tasks. Future work includes object-specific properties (e.g., fragility), dynamic object interactions, and fine-grained occlusion analysis.

\clearpage
{
    \small
    \bibliographystyle{ieeenat_fullname}
    \bibliography{paper_refs}
}

\clearpage
\appendix
\setcounter{table}{0}
\setcounter{figure}{0}
\setcounter{equation}{0}
\renewcommand{\thetable}{S\arabic{table}}
\renewcommand{\thefigure}{S\arabic{figure}}
\renewcommand{\theequation}{\Alph{section}.\arabic{equation}}
\renewcommand{\thesubsection}{\thesection.\arabic{subsection}}
\numberwithin{equation}{section}
\makeatletter
\@ifpackageloaded{hyperref}{%
  \renewcommand{\theHtable}{supp-en.\arabic{table}}%
  \renewcommand{\theHfigure}{supp-en.\arabic{figure}}%
  \renewcommand{\theHsection}{supp-en.\Alph{section}}%
  \renewcommand{\theHsubsection}{\theHsection.\arabic{subsection}}%
  \renewcommand{\theHequation}{\theHsection.\arabic{equation}}%
}{}
\makeatother

\providecommand{\SuppContentsEntry}[3]{%
  \par\noindent\begingroup#3%
  \if\relax\detokenize{#3}\relax\hspace*{1.2em}\fi%
  \makebox[2.8em][l]{\hyperref[#1]{\ref*{#1}}}%
  \hyperref[#1]{#2}\nobreak\leaders\hbox to 0.55em{\hss.\hss}\hfill\nobreak%
  \makebox[1.6em][r]{\hyperref[#1]{\pageref*{#1}}}\par\endgroup
}
\twocolumn[{
  \begin{minipage}{\textwidth}
    \centering
    {\Large\bfseries\thetitle\par}
    \vspace{0.5em}
    {\Large Supplementary Material\par}
    \vspace{1.0em}
    \begingroup
    \setlength{\fboxsep}{10pt}
    \noindent\colorbox[rgb]{0.95,0.97,0.99}{%
      \begin{minipage}{\dimexpr\textwidth-2\fboxsep\relax}
        \raggedright
        {\large\bfseries Contents\par}
        \vspace{3pt}
        {\color[rgb]{0.80,0.84,0.88}\hrule height 0.4pt}
        \vspace{5pt}
        \small
        \setlength{\parskip}{1pt}
        \setlength{\parindent}{0pt}
        \SuppContentsEntry{sec:benchmark_details_supp}{Scene Construction and Evaluation Protocol}{\bfseries}
        \SuppContentsEntry{sec:suppen_scene_construction}{Scene Construction}{}
        \SuppContentsEntry{sec:suppen_evaluation}{Task Completion and Low-Disturbance Evaluation}{}
        \SuppContentsEntry{sec:method_details_supp}{Implementation and Training Settings}{\bfseries}
        \SuppContentsEntry{sec:suppen_geometry}{Observed Geometry and Joint Generation}{}
        \SuppContentsEntry{sec:training_corpus_supp}{Training Data and Objective}{}
        \SuppContentsEntry{sec:process_supp}{Additional Experiments}{\bfseries}
        \SuppContentsEntry{sec:suppen_phase_coverage}{Reached Groups and Phase Visits}{}
        \SuppContentsEntry{sec:suppen_success_conditioned}{Phase Disturbance in Successful Episodes}{}
        \SuppContentsEntry{sec:suppen_restoration}{Three-Second State-Retention and Restoration Continuations}{}
        \SuppContentsEntry{sec:history_intervention_supp}{History-Intervention Settings and Paired Statistics}{}
        \SuppContentsEntry{sec:suppen_history_uncertainty}{Paired Bootstrap Analysis of History Interventions}{}
        \SuppContentsEntry{sec:inference_cost_profile_supp}{Inference-Cost Measurement Settings}{}
        \SuppContentsEntry{sec:suppen_real_robot}{Real-Robot Experiments}{\bfseries}
        \SuppContentsEntry{sec:suppen_real_setup}{Platform and Tasks}{}
        \SuppContentsEntry{sec:suppen_real_outcomes}{Task Completion and Disturbance to Surrounding Objects}{}
      \end{minipage}%
    }
    \endgroup
  \end{minipage}
  \vspace{1em}
}]

\setlength{\textfloatsep}{10pt plus 2pt minus 2pt}
\setlength{\floatsep}{9pt plus 2pt minus 2pt}
\setlength{\dbltextfloatsep}{10pt plus 2pt minus 2pt}
\setlength{\dblfloatsep}{9pt plus 2pt minus 2pt}
\makeatletter
\setlength{\@fptop}{0pt}
\setlength{\@fpsep}{12pt}
\setlength{\@fpbot}{0pt plus 1fil}
\setlength{\@dblfptop}{0pt}
\setlength{\@dblfpsep}{12pt}
\setlength{\@dblfpbot}{0pt plus 1fil}
\makeatother

\section{Scene Construction and Evaluation Protocol}
\label{sec:benchmark_details_supp}

\subsection{Scene Construction}
\label{sec:suppen_scene_construction}

RoboClutter constructs cluttered manipulation layouts for 24 LIBERO-90 tasks,
preserving their language instructions, task-relevant objects, and official
success conditions. Each task uses three official initial states, crossed
with two, four, or six hazard objects and conditions without or with additional
obstacles. This yields 432 layouts (216 matched layout pairs) across
72 task/initial-state groups. Hazard objects are non-task objects included in disturbance
evaluation. Additional obstacles modify sightlines and available manipulation
space and are excluded from the hazard-object counts.

Recorded reference traces guide construction for 398 layouts. For the remaining
34 layouts without a recorded reference trace, kinematic proxies are
used to check static placement clearance and sampled-pose visibility.

Examples of layouts and their matched pairs are shown in
Figure~\ref*{fig:benchmark_overview} of the main paper.

\subsection{Task Completion and Low-Disturbance Evaluation}
\label{sec:suppen_evaluation}

Let $S_{\ell r}$ denote official task success at the end of run $r$ in
layout $\ell$. For the hazard-object set $\mathcal R$, episode disturbance is
\begin{equation}
  D_{\ell r}=\max_{j\in\mathcal R}\max_t
  \left\|x_j(t)-x_j(0)\right\|_2.
  \label{eq:suppen_episode_displacement}
\end{equation}
With threshold $\delta=0.02\,\mathrm m$, task success rate (SR), disturbance
rate (DR), and low-disturbance success rate (LDSR) are
\begin{equation}
\begin{aligned}
  \mathrm{SR}_{\ell}&=\frac{1}{n_\ell}\sum_r S_{\ell r},\\
  \mathrm{DR}_{\ell}&=\frac{1}{n_\ell}\sum_r
       \mathbf 1[D_{\ell r}\geq\delta],\\
  \mathrm{LDSR}_{\ell}&=\frac{1}{n_\ell}\sum_r
       S_{\ell r}\mathbf 1[D_{\ell r}<\delta].
\end{aligned}
\label{eq:suppen_episode_metrics}
\end{equation}
Statistics first average the $n_\ell$ runs within each layout, then
layouts within each task/initial-state group, and finally all 72 groups
with equal weight.

Execution is divided into initial approach, task interaction,
disengagement/re-approach, and post-success phases using contact with task
objects, grasping, and first official success. Task interaction and
disengagement/re-approach can be entered repeatedly. Each positive-duration
contiguous interval constitutes one phase visit. Control continues for
three seconds after first official success, with the post-success label
retained throughout this interval.

For visit $w$, displacement is measured relative to object positions at
entry, yielding phase disturbance $D_w$. Phase LDSR requires $D_w<\delta$
and final success of the enclosing episode. Visits are scored within each
layout, followed by averaging over reached layouts and task/initial-state
groups.

Risk-contact filtering removes normal grasping, initial support, target
placement, and expected fixture-operation contacts. For a retained entity
pair, normal force must exceed $0.1\,\mathrm N$ and accumulated qualifying
duration must be at least $0.01\,\mathrm s$. Contacts separated by gaps of
at most $0.05\,\mathrm s$ are merged. Each event is assigned to the phase
at its onset. Contact frequency is reported as events per ten seconds of
actual phase exposure.

\section{Implementation and Training Settings}
\label{sec:method_details_supp}

\subsection{Observed Geometry and Joint Generation}
\label{sec:suppen_geometry}

Conditioned on RGB history, observed surface history, robot state, and a
language instruction, OCC-WAM jointly predicts future video, actions, and
complete occupancy geometry. In simulation, surface observations are
constructed by first-hit ray sampling from calibrated bird's-eye, front,
and wrist cameras. Unobserved encoder entries are zero-filled and remain
semantically unknown.

The geometry encoder has a coarse workspace branch and a fine
gripper-local branch. A history adapter fuses geometric tokens across time,
including their spatial positions, scales, observation coverage, and
temporal information, and injects them into the video--action DiT. Main
specifications are listed in Table~\ref{tab:suppen_implementation}.

\begin{table}[t]
\centering\footnotesize
\setlength{\tabcolsep}{3pt}
\renewcommand{\arraystretch}{1.14}
\renewcommand{\thetable}{S1}
\caption{Main implementation settings of OCC-WAM.}
\label{tab:suppen_implementation}
\begin{tabularx}{\columnwidth}{@{}p{0.30\columnwidth}X@{}}
\toprule
Setting & Specification \\
\midrule
Workspace geometry & $4\,\mathrm{cm}$ grid; padded crop $45\!\times\!40\!\times\!56$; 36 tokens \\
Gripper-local geometry & $1\,\mathrm{cm}$ grid; $32^3$ crop; 64 tokens \\
Geometry-token channels & 32 \\
History adapter & Width 256; 8 attention heads; injected at backbone layers 9 and 19 \\
Sampling rates & Actions: $15\,\mathrm{Hz}$; video and occupancy: $5\,\mathrm{Hz}$ \\
Training window & Initial frame plus 32 future video/occupancy positions, aligned with 96 actions \\
Generated chunk & 24 actions and 8 future occupancy snapshots ($1.6\,\mathrm{s}$) \\
\bottomrule
\end{tabularx}
\end{table}

Joint denoising uses asymmetric block-causal attention. Action and video
queries can read noisy occupancy representations in the same block.
Occupancy queries read causal historical visual context, initial
geometry, noisy occupancy, and same-block noisy video, without directly
reading action or state queries. Initial geometry is associated only with
the initial visual context. Future occupancy is packed in groups of four
consecutive snapshots along time, spatial-position, and channel dimensions,
with concatenation along the channel dimension. Decoding restores the
original temporal order.

During closed-loop inference, each request initializes future occupancy
from noise. After joint denoising, the predicted action chunk is executed
and context is updated using newly acquired observations.

\subsection{Training Data and Objective}
\label{sec:training_corpus_supp}

DreamZero (FT), $\pi_{0.5}$ (FT), and OCC-WAM share a fine-tuning corpus
of 5,753 original LIBERO demonstrations and 1,038 obstacle-avoidance
trajectories. The latter are obtained by executing task-preserving
detours in LIBERO-90 scenes with added obstacles and recording the
resulting physical trajectories.

The model augments video and action flow-matching objectives with latent
and voxel supervision for future occupancy. We set $\lambda_a=1$
and $\lambda_o=0.1$. The objective in
Eq.~\ref{eq:loss} expands as
\begin{equation}
\begin{aligned}
\mathcal L_{\mathrm{total}}={}&
  \mathcal L_{\mathrm{video}}+\lambda_a\mathcal L_{\mathrm{action}}\\
 &+0.1\mathcal L_{\mathrm{occ\text{-}FM}}
  +0.1\mathcal L_{\mathrm{voxel}}\\
 &+0.5\mathcal L_{\mathrm{static}}
  +0.1\mathcal L_{\mathrm{gap}}\\
 &+0.05\mathcal L_{\mathrm{Lovasz}}.
\end{aligned}
\label{eq:suppen_training_objective}
\end{equation}
Here, $\mathcal L_{\mathrm{occ\text{-}FM}}$ supervises the flow-matching
velocity of occupancy latents. $\mathcal L_{\mathrm{voxel}}$ is voxelwise
binary cross-entropy with larger weights for dynamically changing cells.
$\mathcal L_{\mathrm{static}}$ supervises absolute occupancy.
$\mathcal L_{\mathrm{gap}}$ penalizes predicted occupancy in empty cells
adjacent to ground-truth occupancy boundaries, and
$\mathcal L_{\mathrm{Lovasz}}$ is a Lov\'asz hinge loss over valid voxels.
The term $\mathcal L_{\mathrm{geom}}$ in Eq.~\ref{eq:loss} collects
these four decoded-geometry losses with the coefficients shown above.
Voxel supervision is computed on sampled future snapshots in the
low-noise interval $0<\sigma\leq0.3$. Video and occupancy encoders and
decoders remain frozen. Gradients pass through the occupancy decoder to
predicted latents, updating the DiT, history adapter, and prediction heads.

\section{Additional Experiments}
\label{sec:process_supp}

\subsection{Reached Groups and Phase Visits}
\label{sec:suppen_phase_coverage}

Tables~\ref{tab:suppen_coverage_none} and~\ref{tab:suppen_coverage_obstacles}
report coverage of the four execution phases for each model in terms of
reached-group coverage ($G$) and phase-visit support ($W$).
Each re-entry counts as another visit.
Phase scores use observed visits and the layout/group averaging hierarchy.

\begin{table}[!t]
\centering\scriptsize
\setlength{\tabcolsep}{2pt}
\renewcommand{\arraystretch}{1.12}

\renewcommand{\thetable}{S2a}
\caption{Phase coverage without additional obstacles. Each entry is $G/W$.}
\label{tab:suppen_coverage_none}
\begin{tabularx}{\columnwidth}{@{}l*{4}{>{\centering\arraybackslash}X}@{}}
\toprule
Method & \makecell{Initial\\approach} & \makecell{Task\\interaction} & \makecell{Disengage /\\re-approach} & \makecell{Post-success\\($3\,\mathrm{s}$)} \\
\midrule
$\pi_{0.5}$ & $72 / 2160$ & $60 / 5614$ & $60 / 4851$ & $31 / 494$ \\
GR00T & $72 / 2160$ & $52 / 3381$ & $49 / 2820$ & $21 / 292$ \\
OpenVLA-OFT & $72 / 2160$ & $43 / 3713$ & $37 / 3257$ & $8 / 170$ \\
Fast-WAM & $72 / 2160$ & $45 / 2936$ & $42 / 2125$ & $13 / 233$ \\
LingBot-VA & $72 / 2160$ & $60 / 3160$ & $58 / 2664$ & $28 / 408$ \\
$\pi_{0.5}$ (FT) & $72 / 2160$ & $71 / 6914$ & $68 / 5671$ & $67 / 1203$ \\
DreamZero (FT) & $72 / 2160$ & $72 / 4621$ & $69 / 3077$ & $70 / 1640$ \\
OCC-WAM & $72 / 2160$ & $72 / 4025$ & $71 / 2469$ & $72 / 1760$ \\
\bottomrule
\end{tabularx}

\end{table}

\begin{table}[!t]
\centering\scriptsize
\setlength{\tabcolsep}{2pt}
\renewcommand{\arraystretch}{1.12}

\renewcommand{\thetable}{S2b}
\caption{Phase coverage with additional obstacles. Each entry is $G/W$.}
\label{tab:suppen_coverage_obstacles}
\begin{tabularx}{\columnwidth}{@{}l*{4}{>{\centering\arraybackslash}X}@{}}
\toprule
Method & \makecell{Initial\\approach} & \makecell{Task\\interaction} & \makecell{Disengage /\\re-approach} & \makecell{Post-success\\($3\,\mathrm{s}$)} \\
\midrule
$\pi_{0.5}$ & $72 / 2160$ & $59 / 5325$ & $58 / 4621$ & $32 / 447$ \\
GR00T & $72 / 2160$ & $52 / 3434$ & $49 / 2921$ & $18 / 240$ \\
OpenVLA-OFT & $72 / 2160$ & $42 / 4174$ & $37 / 3762$ & $5 / 130$ \\
Fast-WAM & $72 / 2160$ & $50 / 3540$ & $49 / 2794$ & $13 / 186$ \\
LingBot-VA & $72 / 2160$ & $65 / 3254$ & $62 / 2828$ & $32 / 390$ \\
$\pi_{0.5}$ (FT) & $72 / 2160$ & $71 / 7001$ & $69 / 6158$ & $56 / 786$ \\
DreamZero (FT) & $72 / 2160$ & $71 / 4659$ & $70 / 3367$ & $65 / 1427$ \\
OCC-WAM & $72 / 2160$ & $72 / 4687$ & $70 / 3394$ & $71 / 1406$ \\
\bottomrule
\end{tabularx}

\end{table}

Models differ in their coverage of later phases. For example, with
additional obstacles, DreamZero (FT) and OCC-WAM reach the post-success
phase in 65 and 71 task/initial-state groups, respectively.

\subsection{Phase Disturbance in Successful Episodes}
\label{sec:suppen_success_conditioned}

To examine physical behavior within successful executions, we report
success-conditioned phase disturbance, $\mathrm{DR}\mid S$. For each
layout $\ell$ and phase $p$, we retain only visits belonging to episodes
that succeed at termination. We calculate the fraction with hazard-object
translation of at least $2\,\mathrm{cm}$ relative to visit entry, then
average over eligible layouts and task/initial-state groups.
Tables~\ref{tab:suppen_success_none} and~\ref{tab:suppen_success_obstacles}
report results for eight methods under both obstacle conditions.

\begin{table}[!t]
\centering\scriptsize
\setlength{\tabcolsep}{2pt}
\renewcommand{\arraystretch}{1.12}

\renewcommand{\thetable}{S3a}
\caption{Success-conditioned phase disturbance without additional obstacles (\%). Only visits from episodes succeeding at termination are included.}
\label{tab:suppen_success_none}
\label{tab:success_conditional_dr_supp}
\begin{tabularx}{\columnwidth}{@{}l*{4}{>{\centering\arraybackslash}X}@{}}
\toprule
Method & \makecell{Initial\\approach} & \makecell{Task\\interaction} & \makecell{Disengage /\\re-approach} & \makecell{Post-success\\($3\,\mathrm{s}$)} \\
\midrule
$\pi_{0.5}$ & $9.14$ & $5.17$ & $1.57$ & $6.22$ \\
GR00T & $0.00$ & $1.42$ & $0.00$ & $4.00$ \\
OpenVLA-OFT & $0.00$ & $0.00$ & $0.00$ & $20.83$ \\
Fast-WAM & $19.34$ & $14.22$ & $9.81$ & $12.86$ \\
LingBot-VA & $1.63$ & $5.23$ & $0.74$ & $2.97$ \\
$\pi_{0.5}$ (FT) & $5.22$ & $1.90$ & $0.29$ & $0.11$ \\
DreamZero (FT) & $4.67$ & $1.58$ & $1.40$ & $2.55$ \\
OCC-WAM & $2.08$ & $1.08$ & $0.64$ & $1.19$ \\
\bottomrule
\end{tabularx}

\end{table}

\begin{table}[!t]
\centering\scriptsize
\setlength{\tabcolsep}{2pt}
\renewcommand{\arraystretch}{1.12}

\renewcommand{\thetable}{S3b}
\caption{Success-conditioned phase disturbance with additional obstacles (\%).}
\label{tab:suppen_success_obstacles}
\begin{tabularx}{\columnwidth}{@{}l*{4}{>{\centering\arraybackslash}X}@{}}
\toprule
Method & \makecell{Initial\\approach} & \makecell{Task\\interaction} & \makecell{Disengage /\\re-approach} & \makecell{Post-success\\($3\,\mathrm{s}$)} \\
\midrule
$\pi_{0.5}$ & $3.41$ & $5.97$ & $1.81$ & $10.58$ \\
GR00T & $2.94$ & $1.62$ & $3.57$ & $4.66$ \\
OpenVLA-OFT & $0.00$ & $0.00$ & $0.00$ & $0.00$ \\
Fast-WAM & $21.15$ & $16.41$ & $0.97$ & $21.33$ \\
LingBot-VA & $0.12$ & $2.83$ & $2.22$ & $9.34$ \\
$\pi_{0.5}$ (FT) & $3.60$ & $1.97$ & $0.47$ & $0.20$ \\
DreamZero (FT) & $3.99$ & $3.46$ & $2.58$ & $4.71$ \\
OCC-WAM & $2.56$ & $1.70$ & $1.41$ & $2.24$ \\
\bottomrule
\end{tabularx}

\end{table}

With additional obstacles, OCC-WAM reduces conditional disturbance relative
to DreamZero (FT) by 1.76, 1.17, and 2.47 percentage points during task
interaction, disengagement/re-approach, and post-success, respectively.

\subsection{Three-Second State-Retention and Restoration Continuations}
\label{sec:suppen_restoration}

We select one disturbed state from each of 63 layouts with additional obstacles.

Branch $N$ retains the disturbed physical state. Branch $R$ restores
eligible non-task objects that have never been grasped and are not
currently touching the robot to their episode-initial poses and velocities.
The robot, task objects, and additional obstacles retain their saved states.
Before each three-second continuation, policy history is cleared
and the same seed is supplied when resetting the policy.
Disturbance is the maximum hazard-object translation relative to each
branch's state at the start of the continuation window.
Table~\ref{tab:suppen_restoration} reports paired differences
$N-R$. Starting-state strata are assigned from pre-continuation contact
and grasp states; continuation windows can cross phase boundaries.

\begin{table}[t]
\centering\footnotesize
\setlength{\tabcolsep}{4pt}
\renewcommand{\arraystretch}{1.15}
\renewcommand{\thetable}{S4}
\caption{Three-second paired restoration for DreamZero (FT). Differences are in cm; brackets give 95\% intervals from 20,000 task-cluster bootstrap resamples. Tasks can appear in multiple strata.}
\label{tab:suppen_restoration}
\begin{tabularx}{\columnwidth}{@{}Xrrr@{}}
\toprule
Starting stratum & Starts & Tasks & \makecell{Max. additional\\translation: $N-R$} \\
\midrule
\makecell[l]{Approach /\\fixture operation} & $23$ & $9$ & $+2.35 [1.02, 3.89]$ \\
Grasp / transport & $21$ & $11$ & $+1.04 [-1.06, 2.73]$ \\
\makecell[l]{Release /\\re-approach} & $19$ & $12$ & $+1.76 [0.46, 2.87]$ \\
Post-success & $0$ & $0$ & \textemdash \\
All starts & $63$ & $19$ & $+1.74 [0.61, 2.83]$ \\
\bottomrule
\end{tabularx}
\end{table}

Retaining the disturbed state increases maximum additional
hazard-object translation over three seconds by $1.74\,\mathrm{cm}$
(95\% task-clustered bootstrap interval $[0.61,2.83]$).

\subsection{History-Intervention Settings and Paired Statistics}
\label{sec:history_intervention_supp}

This section supplements the history intervention in Section~5.6 and
Table~7 of the main paper. We use the OCC-WAM checkpoint from
Table~\ref{tab:overall} and compare full
history, currently visible-region history, and quantity-matched random
history. Visible-region history restricts occupied cells in each historical
frame to the support of the current three-view first-hit observation;
removed entries are zero-filled and re-encoded. For random history, the
visible-region retention budget is first computed on that setting's own
current state. The same number of cells is then retained uniformly from
the original occupied cells in each historical frame and grid. All three
settings preserve the current surface observation, RGB history, language, and robot
state.

We select 860 layout--seed pairs from the main evaluation runs for the
history-intervention study. Results are averaged within each layout,
followed by equal-weight averaging over layouts within task/initial-state
groups and then over groups.

SR, DR, and LDSR results are reported in Table~7 of the main paper.
Paired bootstrap analysis is provided in
Section~\ref{sec:suppen_history_uncertainty}.

\subsection{Paired Bootstrap Analysis of History Interventions}
\label{sec:suppen_history_uncertainty}

To quantify uncertainty in the 860 matched layout--seed pairs evaluated in
Table~\ref{tab:ablation}, we apply 20,000 cluster-bootstrap resamples over the
72 task/initial-state groups. Each sampled group retains all constituent
layouts and matched runs across the three history settings. Paired
differences are computed using the same layout/group aggregation as in the
main evaluation. Table~\ref{tab:suppen_history_uncertainty} reports the point
estimates and corresponding 95\% bootstrap confidence intervals. Point
estimates consistently favor full history, including an SR difference of
+3.13 percentage points relative to visible-only history and a DR difference
of $-1.94$ points relative to random subsampling.

\begin{table}[!tb]
\centering\scriptsize
\setlength{\tabcolsep}{2pt}
\renewcommand{\arraystretch}{1.15}
\renewcommand{\thetable}{S5}
\caption{Differences between full and restricted history rates in Table~7 of the main paper (percentage points). Brackets give 95\% intervals from bootstrap resampling of the 72 task/initial-state groups. Positive SR/LDSR and negative DR differences favor full history.}
\label{tab:suppen_history_uncertainty}
\begin{tabularx}{\columnwidth}{@{}l*{3}{>{\centering\arraybackslash}X}@{}}
\toprule
Comparison & $\Delta$SR $\uparrow$ & $\Delta$LDSR $\uparrow$ & $\Delta$DR $\downarrow$ \\
\midrule
\makecell[l]{Full minus\\visible-region\\history} & \makecell{$+3.13$\\$[-0.28, 6.57]$} & \makecell{$+2.20$\\$[-1.23, 5.65]$} & \makecell{$-0.94$\\$[-2.92, 0.97]$} \\
\makecell[l]{Full minus\\random\\history} & \makecell{$+0.28$\\$[-2.64, 3.24]$} & \makecell{$+0.48$\\$[-2.50, 3.52]$} & \makecell{$-1.94$\\$[-4.31, 0.23]$} \\
\bottomrule
\end{tabularx}
\end{table}

\setlength{\dblfloatsep}{8pt plus 2pt minus 2pt}
\setlength{\dbltextfloatsep}{12pt plus 2pt minus 2pt}
\begin{figure*}[t]
  \centering
  \includegraphics[width=0.56\textwidth]{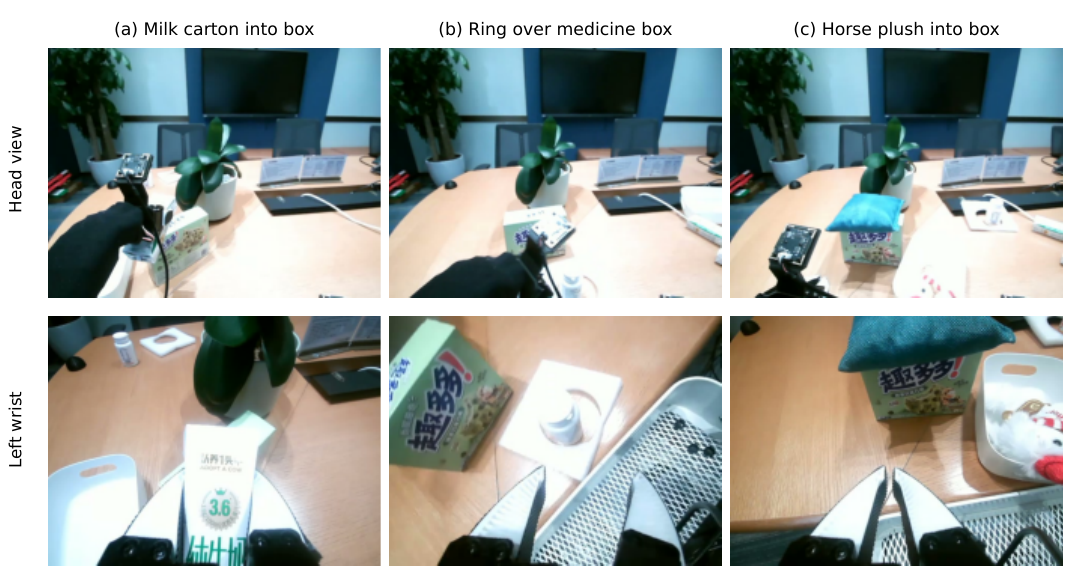}
  \caption{Example observations from real-robot executions of OCC-WAM with
  additional obstacles. Columns show the milk-carton, ring, and horse-plush
  tasks, respectively. The top and bottom rows show the head-camera and
  left-wrist-camera views.}
  \label{fig:suppen_real_examples}
\end{figure*}

\begin{table*}[!t]
\centering\footnotesize
\setlength{\tabcolsep}{3pt}
\renewcommand{\arraystretch}{1.15}
\renewcommand{\thetable}{S6}
\caption{Real-robot outcomes. Each task--method pair includes ten trials without additional obstacles and ten with additional obstacles, giving twenty trials in the combined panel. SR is successes / trials; DR and LDSR are disturbed and successful-undisturbed trial counts.}
\label{tab:suppen_real_results}
\begin{tabular*}{\textwidth}{@{\extracolsep{\fill}}ll*{9}{r}@{}}
\toprule
 & & \multicolumn{3}{c}{(a) Without additional obstacles} & \multicolumn{3}{c}{(b) With additional obstacles} & \multicolumn{3}{c}{(c) Combined} \\
\cmidrule(lr){3-5}\cmidrule(lr){6-8}\cmidrule(lr){9-11}
Task & Method & SR $\uparrow$ & DR $\downarrow$ & LDSR $\uparrow$ & SR $\uparrow$ & DR $\downarrow$ & LDSR $\uparrow$ & SR $\uparrow$ & DR $\downarrow$ & LDSR $\uparrow$ \\
\midrule
\makecell[l]{Milk carton\\into white box} & $\pi_{0.5}$ & 8/10 & 4 & 6 & 10/10 & 7 & 3 & 18/20 & 11 & 9 \\
 & OCC-WAM & 10/10 & 0 & 10 & 9/10 & 4 & 6 & 19/20 & 4 & 16 \\
\midrule
\makecell[l]{White ring\\over medicine box} & $\pi_{0.5}$ & 5/10 & 2 & 4 & 4/10 & 4 & 3 & 9/20 & 6 & 7 \\
 & OCC-WAM & 7/10 & 2 & 5 & 6/10 & 2 & 4 & 13/20 & 4 & 9 \\
\midrule
\makecell[l]{White horse plush\\into white box} & $\pi_{0.5}$ & 8/10 & 3 & 6 & 4/10 & 5 & 1 & 12/20 & 8 & 7 \\
 & OCC-WAM & 9/10 & 1 & 9 & 7/10 & 4 & 4 & 16/20 & 5 & 13 \\
\midrule
Overall & $\pi_{0.5}$ & 21/30 & 9 & 16 & 18/30 & 16 & 7 & 39/60 & 25 & 23 \\
 & OCC-WAM & 26/30 & 3 & 24 & 22/30 & 10 & 14 & 48/60 & 13 & 38 \\
\bottomrule
\end{tabular*}
\end{table*}

\subsection{Inference-Cost Measurement Settings}
\label{sec:inference_cost_profile_supp}

For the inference-cost profile in Table~6, we compare the DreamZero
backbone and a configuration with geometric conditioning on the same NVIDIA
A800-SXM4-80GB, using BF16 and batch size one. Both use the same
three-camera RGB history, with lengths of 1, 9, 17, and 25 frames. Each
request performs 16 denoising steps and outputs 24 actions. For each
configuration, eight warm-up requests are excluded, followed by 20
measured requests, five for each history length. CUDA is synchronized
before and after each call. We report mean latency, sample standard
deviation, and peak allocated GPU memory.

Timing covers input processing, video encoding, and action generation
with precomputed occupancy latents, measuring inference separately from
online geometry construction, occupancy encoding, communication, and simulation.

\section{Real-Robot Experiments}
\label{sec:suppen_real_robot}

\subsection{Platform and Tasks}
\label{sec:suppen_real_setup}

We evaluate XLeRobot on the milk-carton, ring-placement, and horse-plush
tasks shown in Figure~\ref{fig:suppen_real_examples}. Experiments examine
disturbance to surrounding non-task objects during grasping, transport,
and placement. The geometric-input pipeline transforms calibrated LiDAR
surface points into a common coordinate frame and voxelizes them to form
surface history. RGB and robot state provide visual and proprioceptive
conditions.

Trials are grouped by task, method, and obstacle condition.
Task completion and disturbance to surrounding objects are
assessed manually. Table~\ref{tab:suppen_real_results} compares $\pi_{0.5}$
and OCC-WAM.

\subsection{Task Completion and Disturbance to Surrounding Objects}
\label{sec:suppen_real_outcomes}

We evaluate ten trials per task--method--condition setting, giving 120 trials
in total.
Let $S_r\in\{0,1\}$ and $D_r\in\{0,1\}$ denote task completion and
disturbance in trial $r$, respectively.
SR reports successes / trials. The DR
and LDSR columns report $N_D=\sum_r D_r$ and
$N_{\mathrm{LD}}=\sum_r S_r(1-D_r)$, respectively: disturbed trials and
successful-undisturbed trials.

Across sixty trials per method, OCC-WAM completes 48 trials, including 38 without disturbance,
compared with 39 and 23 for $\pi_{0.5}$. Disturbed executions number 13 and
25, respectively, consistent with improved completion and reduced
disturbance in simulation.

\clearpage

\end{document}